\documentclass[letterpaper]{article} 
\usepackage{aaai2027}  
\usepackage[hyphens]{url}  
\usepackage{graphicx} 
\usepackage{natbib}  
\usepackage{caption} 
\usepackage[ruled,vlined,linesnumbered]{algorithm2e}

\usepackage{booktabs}
\usepackage{tabularx}
\usepackage{makecell}
\usepackage{multirow}
\usepackage{colortbl}
\usepackage{microtype}
\newcolumntype{L}{>{\raggedright\arraybackslash}X}
\newcolumntype{C}{>{\centering\arraybackslash}X}
\definecolor{light-gray}{gray}{0.9}

\usepackage{amsmath}
\usepackage{amssymb}
\usepackage[capitalise]{cleveref}
\newcommand{\seedacc}[2]{\makecell[c]{#1\\[-1pt]{\scriptsize$\pm #2$}}}

\title{Exposing Lattice-Consistent Generative Traces via Sine-Based Nonlinear Embedding}
\author{
    Shilei Zhao\textsuperscript{\rm 1,2},
    Wenxuan Liu\textsuperscript{\rm 3},
    Xuemei Jia\textsuperscript{\rm 1},
    Xian Zhong\textsuperscript{\rm 4,3},
    Zheng Wang\textsuperscript{\rm 1,}\corresponding,
    Yinqiang Zheng\textsuperscript{\rm 2}
}
\affiliations{
    \textsuperscript{\rm 1}National Engineering Research Center for Multimedia Software, School of Computer Science, Wuhan University\\
    \textsuperscript{\rm 2}Next Generation Artificial Intelligence Research Center, The University of Tokyo\\
    \textsuperscript{\rm 3}State Key Laboratory for Multimedia Information Processing, School of Computer Science, Peking University\\
    \textsuperscript{\rm 4}Hubei Key Laboratory of Transportation Internet of Things, School of Artificial Intelligence, Wuhan University of Technology\\
    \{shileizhao97, jiaxuemeiL, wangzwhu\}@whu.edu.cn, liuwx66@pku.edu.cn, zhongx@whut.edu.cn, yqzheng@ai.u-tokyo.ac.jp
}

\begin{document}
\maketitle

\begin{abstract}
Photorealistic image generation poses a growing challenge for digital image forensics. Existing detectors exploit frequency patterns, noise residuals, and local pixel dependencies, yet the resulting cues can vary with image content, generator architecture, and post-processing. We revisit upsampling-related traces from a representation perspective. Discrete upsampling assigns output pixels to recurring positions within an upsampling cell. Although the resulting residual patterns and magnitudes can vary across images and generators, their statistics can depend on these recurring lattice phases. We hypothesize that a detector can exploit this spatial organization more effectively when local intensity variations are presented in a suitable input representation. To this end, we introduce a sine-based nonlinear intensity embedding that converts additive residual variations into bounded, content-gated responses while retaining their pixel locations. An exact trigonometric analysis characterizes this response and distinguishes the intensity-domain period from the spatial upsampling factor. We then select the patch with the highest structural energy in the embedded image and classify it with a convolutional network. On \textsc{GenImage}, the method achieves $(98.92 \pm 0.03)$\% mean accuracy and 99.92\% mean average precision across eight generator subsets, with accuracy above 98\% on each subset. 
These results show that a pointwise intensity embedding and a single local patch can support effective detection across the evaluated generators.
\end{abstract}

\begin{links}
    \link{Code}{https://github.com/zsl1997/Sine-Detection}
\end{links}

\section{Introduction}

The rapid advancement of generative models has enabled the synthesis of highly realistic images that are often difficult to distinguish from real photographs. While this progress has fueled diverse creative applications, it also raises concerns about misinformation, digital forensics, and image authenticity verification~\cite{safe,ha2024organic}. A practical detector must remain effective as new generators appear and as images undergo resizing, compression, and other forms of post-processing.

\begin{figure}[!t]
    \centering
    \includegraphics[width=\linewidth]{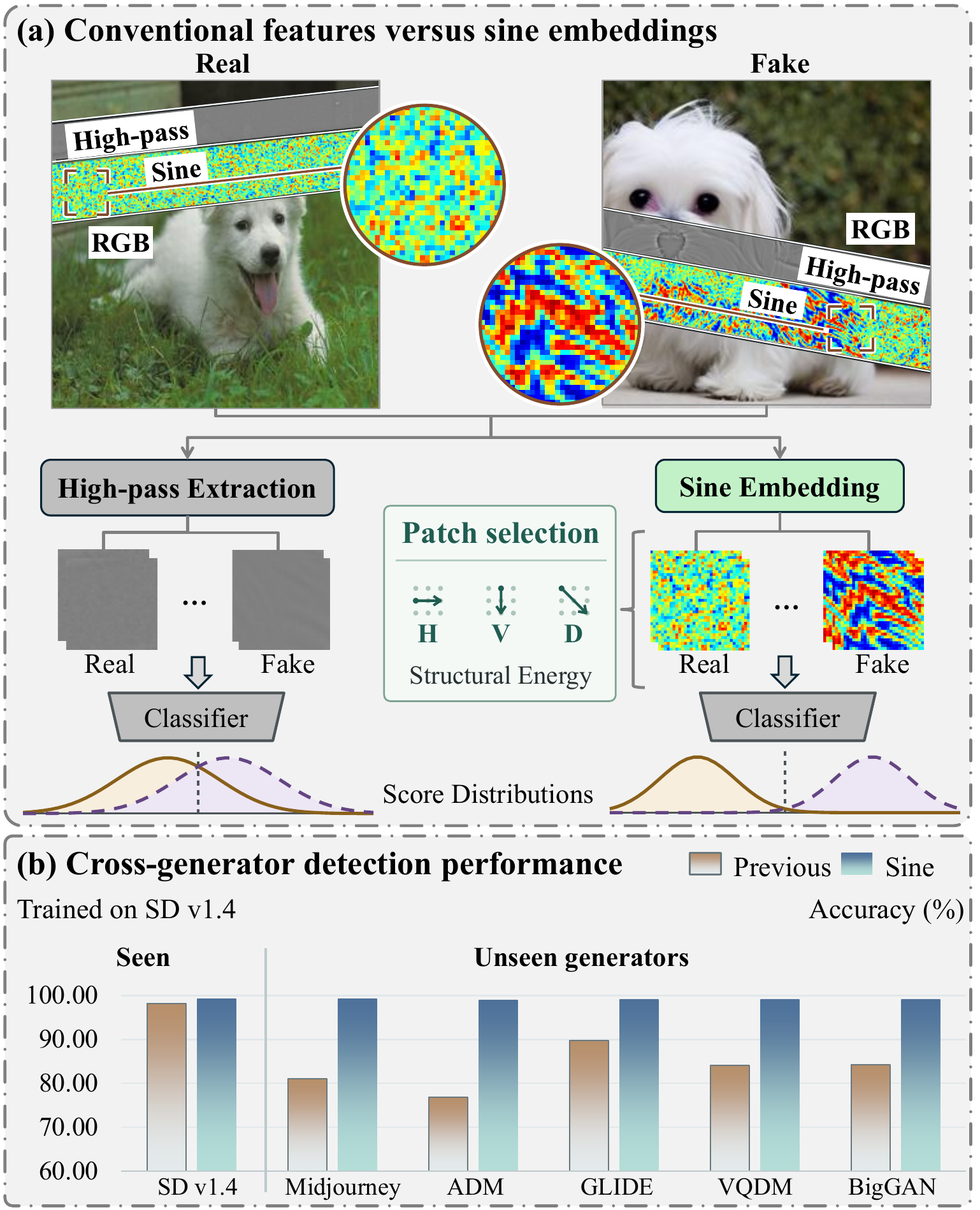}
    \caption{Feature representations and cross-generator detection. (a) High-pass residuals and sine embeddings for a real and a generated image. The sine branch selects the patch with the highest structural energy, computed as the sum of absolute horizontal (H), vertical (V), and diagonal (D) pixel differences. (b) Detection accuracy of Sine and prior methods trained on SD v1.4, evaluated on the training generator and five unseen generators.}
    \label{previous}
\end{figure}

A prominent line of work seeks discriminative low-level representations, including frequency patterns~\cite{eccv/F3Net,frequency1}, noise residuals~\cite{aaai-noise,noise2}, texture cues~\cite{LGrad,cvpr/GramNet}, and reconstruction discrepancies~\cite{DIRE,Aeroblade,SemGIR}. FreDect~\cite{FreDect} and NPR~\cite{cvpr/NPR}, for example, show that decoding and upsampling can leave detectable spectral anomalies or local pixel dependencies. These approaches expose different aspects of generative traces, but they face a common challenge: the responses used for detection depend on both the synthesis process and the image itself. High-frequency responses can reflect ordinary edges and textures, local differences can contain camera or compression effects, and the same type of upsampling operation can yield different residual patterns as its input features vary. Consequently, a cue that separates real and generated images for one generator can become less informative for another. This motivates a representation question: which aspect of a weak upsampling trace can remain useful when its pattern and magnitude change?

We hypothesize that part of the transferable information lies in how local residual statistics are organized over the output grid. Generative pipelines commonly use transposed convolution, interpolation, pixel shuffle, or related discrete upsampling operations. These operations assign output pixels to recurring relative positions within the upsampling cell, which we call \textit{lattice phases}. Different phases can receive different responses because they use different kernel weights, interpolation neighborhoods, or channel assignments. The residual can therefore vary from one cell to the next while its statistics still depend on the phase within the cell. We refer to this organization as \textit{lattice consistency}. This view can explain why different generators exhibit different spectral patterns while their outputs still contain phase-conditioned structure. In RGB or directly extracted residuals, however, such weak structure can be difficult to distinguish from stronger image content, as illustrated in \cref{previous}(a).

To make these structures easier for a classifier to use, we introduce a \textit{sine-based nonlinear intensity embedding}. The mapping acts independently on each RGB channel and retains the spatial location of every mapped value. Its response to an additive residual depends jointly on the residual magnitude and the underlying intensity. The same residual perturbation can therefore produce different responses at different background intensities, with the response bounded by the sine map. An exact trigonometric identity characterizes this content-dependent behavior. The period of the mapping is defined in intensity units, while the lattice phases are defined on the spatial grid. This distinction lets us reason about how the embedding changes the presentation of weak local variations and how a spatial classifier can use the resulting neighborhood patterns.

Trace visibility also varies across an image. We therefore score patches in the embedded image by aggregating horizontal, vertical, and diagonal differences, then retain the patch with the highest structural energy. The score identifies regions with strong local variation, including regions with natural texture. The classifier learns which patterns in the selected patch are indicative of generated images. This design combines a pointwise transform with a single-patch classifier, as illustrated in \cref{previous}(a).

On \textsc{GenImage}, the method achieves $(98.92 \pm 0.03)$\% mean accuracy and 99.92\% mean average precision across eight generator subsets. It also achieves the highest reported accuracy among the compared methods on the evaluated \textsc{Synthbuster} subsets and the GPT-Image 2 test set. 
The detector uses a single selected patch per image and adds no learned parameters for the embedding.

The main contributions are summarized as threefold:

\begin{itemize}
    \item We characterize upsampling-related traces as phase-conditioned residual statistics associated with recurring positions in the upsampling grid. This formulation accounts for local variation in residual patterns and magnitudes across images and generators.
    \item We introduce a sine-based nonlinear intensity embedding and derive its exact response to an additive residual, showing how local variations become bounded, content-gated responses at the original pixel locations.
    \item We combine the embedding with structural-energy patch selection and evaluate cross-generator detection, robustness to image degradation, and the contributions of the two components across multiple benchmarks.
\end{itemize}

\section{Related Work}

\subsection{Low-Level Feature-Based Methods}

Early detection approaches primarily rely on low-level visual cues, motivated by the observation that generative models often struggle to faithfully reproduce certain properties of real images. Representative methods focus on inconsistencies in the frequency domain~\cite{eccv/F3Net,FreDect,aaai/FreqNet,LNP}, deviations in noise residuals~\cite{aaai-noise,noise2,marra2019gans}, and anomalies in spatial texture patterns~\cite{cvpr/GramNet,LGrad,cvpr/NPR}. \citet{marra2019gans} show that GAN-generated images contain distinctive noise fingerprints that can serve as discriminative cues. DIRE~\cite{DIRE} classifies images based on discrepancies between original outputs and diffusion-based reconstructions. LGrad~\cite{LGrad} extracts gradient maps from pretrained networks as artifact descriptors, while NPR~\cite{cvpr/NPR} demonstrates that upsampling operations can introduce detectable local pixel dependencies. FreqNet~\cite{aaai/FreqNet} emphasizes high-frequency components via frequency convolution to enhance cross-domain generalization, and SDAIE~\cite{SDAIE} leverages camera metadata to model intrinsic imaging properties of real images. In related vision tasks, DAWN uses directional wavelet features to model rain streaks for image deraining~\cite{jiang2023dawn}, while PAD separates Fourier phase and amplitude to exploit structural and radiometric cues in multimodal land cover classification~\cite{zheng2025pad}.

To reduce reliance on training data, several works explore reconstruction- or perturbation-based strategies~\cite{PhyTrace,kachwalaprefilled}. AEROBLADE~\cite{Aeroblade} classifies images using autoencoder reconstruction errors. RIGID~\cite{RIGID} and MINDER~\cite{MINDER} analyze differential responses to perturbations such as noise and blur. Cues used by these approaches may weaken under degradation or distribution shifts. In person re-identification, structural consistency distillation has been used to learn discriminative representations under mixed weather degradations~\cite{zhao2026mdcd}.

\subsection{Pretrained Model-Based Methods}

Recent advances increasingly leverage large-scale pretrained vision-language models~\cite{MRCL,ExDA,zhong2025beyond,bfree}. UnivFD~\cite{cvpr/UnivFD} directly applies frozen CLIP features for linear classification, while FatFormer~\cite{cvpr/FatFormer} incorporates frequency-aware adapters into a frozen CLIP~\cite{CLIP} backbone. De-Fake~\cite{defake} uses CLIP's text encoder to provide auxiliary textual prompts, and Bi-LoRA~\cite{bilora} combines BLIP-2~\cite{blip2} with LoRA~\cite{lora} fine-tuning. C2P-CLIP~\cite{aaai/c2p} further refines CLIP using customized image-text pairs to embed discriminative concepts. \citet{K-FAC} propose a domain continual learning framework to adapt to evolving generative models.

These studies establish that generated images contain frequency anomalies, local dependencies, and upsampling-related traces. Our work complements them by examining how a lightweight nonlinear intensity embedding exposes phase-conditioned residual statistics before classification.

\section{Generative Trace Analysis}
\label{Motivation}

\subsection{Phase-Conditioned Traces from Discrete Upsampling}

We use a conceptual signal decomposition to describe the source of low-level class cues. For an upsampling operation with spatial factor $s$, let $\boldsymbol{\delta}_s$ denote the lattice phase. We write:
\begin{equation}
\begin{aligned}
I_{\mathrm{real}} \left(x,y\right)
    &= S \left(x,y\right)+\epsilon \left(x,y\right),\\
\boldsymbol{\delta}_s \left(x,y\right)
    &= \left(x\bmod s, y\bmod s\right),\\
I_{\mathrm{fake}} \left(x,y\right)
    &= S \left(x,y\right)+B_s \left(x,y\right)+n \left(x,y\right),
\end{aligned}
\label{eq:image_decomposition}
\end{equation}
where $S$ denotes scene-dependent image content, $\epsilon$ collects camera- and processing-dependent residuals, $B_s$ is an upsampling-related trace, and $n$ collects other residual variations. Pixels with the same $\boldsymbol{\delta}_s$ share the same relative position within the upsampling cell. Because kernels, interpolation neighborhoods, or channel-to-space rearrangements can respond differently across phase classes, we use the local approximation:
\begin{equation}
B_s \left(x,y\right)
\approx \sum_j W_j \left(\boldsymbol{\delta}_s \left(x,y\right)\right)
\cdot F_j \left(\left\lfloor x/s\right\rfloor,
                          \left\lfloor y/s\right\rfloor\right),
\label{eq:bias}
\end{equation}
where $F_j$ is a low-resolution feature channel and $W_j$ is phase dependent. As $F_j$ varies spatially, the trace can differ in magnitude at locations sharing the same phase. We use \textit{lattice consistency} to refer to this conditioning of residual statistics on repeated lattice-phase classes.

\subsection{Limitations of Direct Residual Extraction}

Because the trace magnitude is generally small relative to scene content, direct analysis in the RGB domain is difficult. A common alternative is to apply a high-pass operator $\mathcal{F}$ to the image. When the high-pass response of $S$ is small, a conceptual approximation is:
\begin{equation}
\begin{aligned}
R \left(x,y\right) &= \left[\mathcal{F} \left(I\right)\right] \left(x,y\right),\\
R_{\mathrm{real}} \left(x,y\right)
 &\approx \left[\mathcal{F} \left(\epsilon\right)\right] \left(x,y\right),\\
R_{\mathrm{fake}} \left(x,y\right)
 &\approx \left[\mathcal{F} \left(B_s+n\right)\right] \left(x,y\right).
\end{aligned}
\label{eq:residual}
\end{equation}
Such residuals may still mix generator traces with texture, compression, camera-pipeline artifacts, and noise. The overlapping classifier-score distributions in \cref{previous}(a) illustrate the limited separation that can result.

\begin{figure}[!t]
    \centering
    \includegraphics[width=\linewidth]{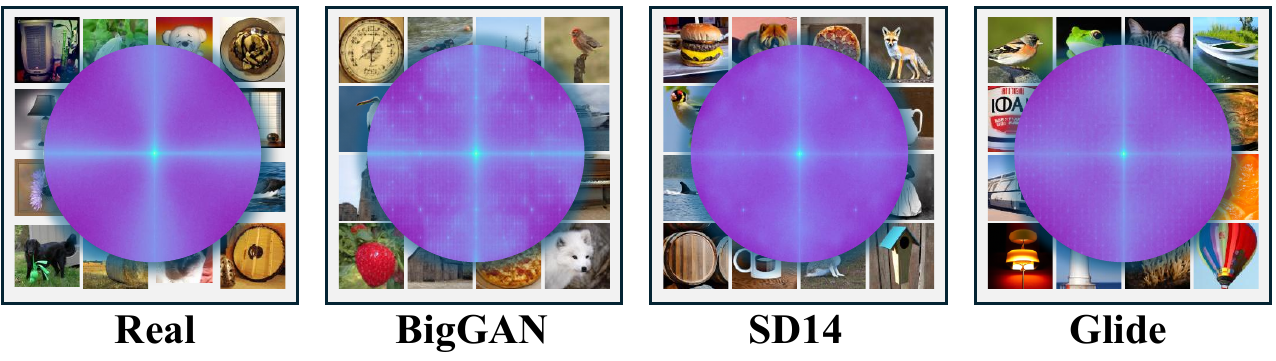}
    \caption{Average power spectra for real images and for images generated by BigGAN, SD v1.4, and GLIDE. The generated groups exhibit localized spectral responses that differ in location and prominence across models.}
    \label{motivation}
\end{figure}

The average spectra in \cref{motivation} show that BigGAN, SD v1.4, and GLIDE differ in the location and prominence of their spectral responses. This variation motivates learning from local residual structure across generators.

\subsection{Sine as a Nonlinear Intensity Embedding}
\label{sec3.3}

To preserve the spatial indexing of these traces, we introduce a pointwise mapping:
\begin{equation}
\begin{aligned}
\mathcal{T}_T \left(I\right) &= \sin \left(\omega I\right),\\
\omega &= \frac{2\pi}{T}.
\end{aligned}
\label{eq:sine}
\end{equation}
The period $T$ is measured in intensity units, while $s$ in \cref{eq:image_decomposition} is a spatial upsampling factor. Let $q=B_s+n$ denote the generated-image residual. The change in response caused by adding $q$ to the content $S$ is given by:
\begin{equation}
\begin{aligned}
\Delta_T \left(S,q\right)
&= \mathcal{T}_T \left(S+q\right)-\mathcal{T}_T \left(S\right)\\
&= 2\cos \left(\omega S+\frac{\omega q}{2}\right)
     \sin \left(\frac{\omega q}{2}\right).
\end{aligned}
\label{eq:exact_response}
\end{equation}
In \cref{eq:exact_response}, the cosine term gates the response by content and can attenuate or cancel it at particular intensities. The resulting embedding exhibits four representational properties:
    \paragraph{Bounded dynamic range.} Pixel intensities are mapped to $[-1,1]$, limiting the magnitude of residual-induced responses.
    \paragraph{Smooth periodic response.} The sine map responds continuously to local intensity variations before rescaling and quantization.
    \paragraph{Spatial-index preservation.} The pointwise mapping retains pixel locations, enabling a spatial network to analyze the resulting phase-conditioned responses.
    \paragraph{Low overhead.} The embedding applies one sine operation per color-channel value and adds no learned parameters.

\section{Proposed Method}

\begin{figure*}[!t]
    \centering
    \includegraphics[width=\linewidth]{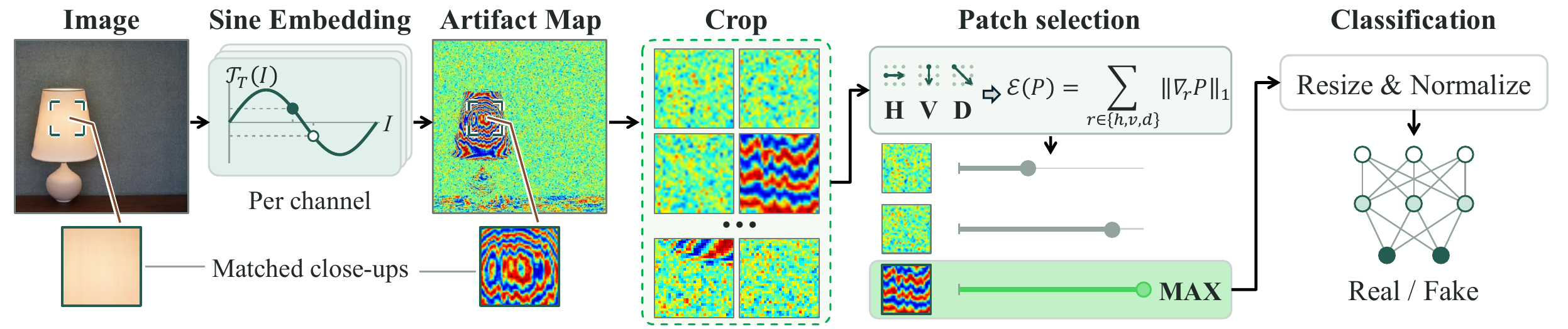}
    \caption{Overview of the detection pipeline. The sine embedding maps the RGB input channel by channel. Horizontal, vertical, and diagonal differences determine the structural-energy score of each embedded patch. The classifier receives the resized patch with the highest score.}
    \label{method}
\end{figure*}

Building on the trace analysis above, we use a periodic pointwise transform on each RGB channel independently to retain the spatial layout of local intensity variations. \Cref{method} illustrates the resulting pipeline: sine embedding, structural-energy patch selection, and trace-aware classification.

\subsection{Sine-Based Nonlinear Intensity Embedding}

For an input image $I$, we apply \cref{eq:sine} independently to each RGB channel. We then rescale and quantize the mapped values to the 8-bit image range before patch scoring:
\begin{equation}
\begin{aligned}
I_{\mathrm{emb}} &= \mathcal{T}_T \left(I\right),\\
\widetilde{I} &= \left\lfloor
    127.5\left(I_{\mathrm{emb}}+1\right)
    \right\rfloor .
\end{aligned}
\label{eq:embedding}
\end{equation}
Before quantization, the sine mapping yields a bounded, smooth, content-gated transformation of local residual variations, as characterized by \cref{eq:exact_response}.

\subsection{Structural-Energy Patch Selection}

Trace observability and image texture vary spatially. We partition $\widetilde{I}$ into $k\times k$ patches, score them by structural energy, and retain the highest-scoring patch:
\begin{equation}
\begin{aligned}
\mathcal{P} &= \left\{P_1,P_2,\ldots,P_N\right\},\\
\mathcal{E} \left(P\right)
  &= \sum_{r\in\left\{h,v,d\right\}}
     \left\|\nabla_r P \right\|_1,\\
P^* &= \operatorname*{arg max}_{P_i\in\mathcal{P}} 
       \mathcal{E} \left(P_i\right),
\end{aligned}
\label{eq:patch_selection}
\end{equation}
where $h$, $v$, and $d$ index horizontal, vertical, and diagonal pixel differences, respectively. This class-agnostic score measures local structure and can also respond strongly to natural texture. We empirically compare maximum-energy selection against random and minimum-energy selection.

\subsection{Trace-Aware Classification}

The selected patch is resized to the target resolution and normalized to $[0,1]$. A convolutional classifier then predicts the probability $\hat{y}$ that the image is generated. We train the classifier using binary cross-entropy:
\begin{equation}
\begin{aligned}
X &= \frac{\operatorname{Resize} \left(
    P^*,\left(H_{\mathrm{in}},W_{\mathrm{in}}\right)\right)}{255},\\
\hat{y} &= f_\theta \left(X\right),\\
\mathcal{L}
  &= -y\log \left(\hat{y}\right)
     -\left(1-y\right)\log \left(1-\hat{y}\right).
\end{aligned}
\label{eq:classification}
\end{equation}
Algorithm~\ref{alg:proposed_method} summarizes the detection process.

\begin{algorithm}[!t]
\caption{Sine-Embedded Generative Image Detection}
\label{alg:proposed_method}
\small
\SetKwInput{AlgoInput}{Input}
\SetKwInput{AlgoParams}{Parameters}
\SetKwInput{AlgoOutput}{Output}
\SetKw{AlgoReturn}{return}

\AlgoInput{RGB image $I$ and classifier $f_\theta$}
\AlgoParams{Intensity period $T$, patch size $k$, and target resolution
    $\left(H_{\mathrm{in}},W_{\mathrm{in}}\right)$}
\AlgoOutput{Predicted probability $\hat{y}$}

$I_{\mathrm{emb}}\gets\mathcal{T}_T \left(I\right)$\;
$\widetilde{I}\gets
    \left\lfloor127.5\left(I_{\mathrm{emb}}+1\right)\right\rfloor$\;
Partition $\widetilde{I}$ into $k\times k$ patches $\mathcal{P}$\;
$E_{\max}\gets-1,\quad P^*\gets\emptyset$\;

\For{each patch $P_i\in\mathcal{P}$}{
    Compute $\mathcal{E} \left(P_i\right)$ using
        \cref{eq:patch_selection}\;
    \If{$\mathcal{E} \left(P_i\right)>E_{\max}$}{
        $E_{\max}\gets\mathcal{E} \left(P_i\right),\quad P^*\gets P_i$\;
    }
}

Compute $X$ by resizing and normalizing $P^*$ as in \cref{eq:classification}\;
$\hat{y}\gets f_\theta \left(X\right)$\;
\AlgoReturn $\hat{y}$\;
\end{algorithm}

\begin{table*}[!t]
\centering
\small
\begin{tabularx}{\linewidth}{@{}lc|CCCCCCCC|C@{}}
\toprule[1pt]
Method & Venue & \makecell{Mid-\\journey} & SD v1.4 & SD v1.5 & ADM & GLIDE & Wukong & VQDM & BigGAN & mAcc \\
\midrule
UnivFD & CVPR'23 & 73.20 & 84.20 & 84.00 & 55.20 & 76.90 & 75.60 & 56.90 & 80.30 & 73.29 \\
DIRE & ICCV'23 & 60.20 & \textbf{99.90} & \textbf{99.80} & 50.90 & 55.00 & 99.20 & 50.10 & 50.20 & 70.66 \\
NPR & CVPR'24 & 81.00 & 98.20 & 97.90 & 76.90 & 89.80 & 96.90 & 84.10 & 84.20 & 88.62 \\
FreqNet & AAAI'24 & 89.60 & 98.80 & 98.60 & 66.80 & 86.50 & 97.30 & 75.80 & 81.40 & 86.85 \\
AIDE & ICLR'25 & 79.38 & 99.74 & 99.76 & 78.54 & 91.82 & 98.65 & 80.26 & 66.89 & 86.88 \\
D$^3$ & CVPR'25 & 70.09 & 99.36 & 99.13 & 53.52 & 58.67 & 93.75 & 58.88 & 58.87 & 74.03 \\
VIB-Net & CVPR'25 & 88.05 & 99.55 & 99.20 & 73.85 & 74.25 & 98.25 & 89.35 & 91.20 & 89.21 \\
MRCL & ACM MM'25 & 87.19 & 99.65 & 99.62 & 79.83 & 92.16 & \textbf{99.59} & 96.47 & 98.68 & 94.15 \\
MiraGe & ACM MM'25 & 83.20 & 98.80 & 98.50 & 82.70 & 91.30 & 97.60 & 92.40 & 96.50 & 92.62 \\
GACL & TMM'26 & 77.45 & 86.90 & 87.21 & 54.11 & 70.95 & 86.56 & 91.95 & \textbf{99.68} & 81.85 \\
SDAIE & TPAMI'26 & 95.40 & 95.80 & 95.70 & 92.90 & 93.10 & 95.00 & 91.50 & 90.50 & 93.74 \\
\rowcolor{light-gray}
Sine  & (Ours) & \seedacc{\textbf{98.47}}{0.08} & \seedacc{99.21}{0.07} & \seedacc{99.26}{0.02} & \seedacc{\textbf{98.49}}{0.15} & \seedacc{\textbf{98.69}}{0.10} & \seedacc{99.12}{0.06} & \seedacc{\textbf{99.13}}{0.05} & \seedacc{99.00}{0.05} & \seedacc{\textbf{98.92}}{0.03} \\
\bottomrule[1pt]
\end{tabularx}
\caption{Detection accuracy (\%) on eight \textsc{GenImage} generator subsets. SD v1.4 is the training generator and is also included in evaluation. For Sine, the upper and lower entries give the mean and standard deviation, respectively, across three runs. The last column reports mean accuracy (mAcc) across the eight subsets. Bold marks the highest displayed accuracy in each column.}
\label{sota_genimage}
\end{table*}

\section{Experimental Results}
\label{sec:experiments}

\subsection{Experimental Setup}

\paragraph{Datasets.} We evaluate on \textsc{GenImage}~\cite{GenImage}, \textsc{Synthbuster}~\cite{synthbuster}, and \textsc{WildRF}~\cite{wildrf}. 
We also evaluate on a balanced test set comprising 200 real images and 200 images generated by GPT-Image 2~\cite{openai_chatgpt_images2}.

\paragraph{Evaluation Metrics.} We report accuracy (Acc) and average precision (AP) as primary metrics. Their means across evaluated subsets are denoted by mAcc and mAP. We also report operation count, parameter count, and inference time.

\paragraph{Implementation Details.} We use ResNet-50~\cite{resnet50} as the backbone and train with Adam~\cite{Adam}, a learning rate of $10^{-4}$, and batch size 64 for 30 epochs on an RTX 4090 GPU. The default period is $T=8$ in the original 8-bit intensity scale. The detector selects one $64\times64$ crop per image and resizes it to $256\times256$ for classification. Thus, the crop size specifies the spatial extent selected from the embedded image, rather than the input resolution of the downstream convolutional classifier.

\paragraph{Baselines.} We compare with CNNSpot~\cite{cvpr/CNNSpoot}, GramNet~\cite{cvpr/GramNet}, LNP~\cite{LNP}, FreDect~\cite{FreDect}, UnivFD~\cite{cvpr/UnivFD}, DIRE~\cite{DIRE}, FreqNet~\cite{aaai/FreqNet}, NPR~\cite{cvpr/NPR}, AIDE~\cite{iclr/AIDE}, C2P-CLIP~\cite{aaai/c2p}, D$^3$~\cite{cvpr/d3}, VIB-Net~\cite{VIB-Net}, MRCL~\cite{MRCL}, MiraGe~\cite{mirage1}, SAFE~\cite{cvprsafe}, GACL~\cite{K-FAC}, and SDAIE~\cite{SDAIE}. 

\subsection{Main Results}

\paragraph{Evaluation on \textsc{GenImage}}

The \textsc{GenImage} comparison uses SD v1.4~\cite{LDM/SD14} as the training generator. In \cref{sota_genimage}, Sine achieves $(98.92 \pm 0.03)$\% mAcc across the eight subsets, compared with 88.62\% for NPR, which also exploits upsampling-related pixel dependencies. On ADM~\cite{Guided/ADM}, GLIDE~\cite{glide}, and BigGAN~\cite{Biggan}, Sine achieves 98.49\%, 98.69\%, and 99.00\%, respectively. These results show that the representation remains useful for the evaluated diffusion and GAN generators beyond the training source.

\paragraph{Evaluation on \textsc{Synthbuster}, \textsc{WildRF}, and GPT-Image 2}

\begin{table*}[!t]
\centering
\setlength{\tabcolsep}{1mm}
\small
\begin{tabularx}{\linewidth}{@{}lc|CCCCC|CCC|C|C@{}}
\toprule[1pt]
\multirow{3}[2]{*}{Method} & \multirow{3}[2]{*}{Venue}
& \multicolumn{5}{c|}{\textsc{Synthbuster}}
& \multicolumn{3}{c|}{\textsc{WildRF}}
& \multirow{3}[2]{*}{\makecell{GPT-\\Image 2}} & \multirow{3}[2]{*}{mAcc} \\
\cmidrule(lr){3-7}\cmidrule(lr){8-10}
& & \makecell{Mid-\\journey-5} & SDXL & \makecell{DALL-E\\2} & \makecell{DALL-E\\3} & Firefly
& \makecell{Face-\\book} & Reddit & Twitter & & \\
\midrule
CNNSpot & CVPR'20 & 49.5 & 49.8 & 50.2 & 49.5 & 50.3 & 50.0 & 50.7 & 50.1 & 58.2 & 50.9 \\
UnivFD & CVPR'23 & 52.4 & 68.0 & 83.5 & 47.3 & 90.7 & 48.8 & 59.5 & 56.0 & 49.5 & 61.7 \\
DIRE & ICCV'23 & 49.7 & 49.9 & 50.0 & 50.0 & 49.9 & 51.9 & \textbf{79.1} & 56.7 & 56.8 & 54.9 \\
NPR & CVPR'24 & 44.9 & 50.3 & 50.2 & 50.6 & 50.4 & 50.0 & 78.3 & 51.8 & 58.2 & 53.9 \\
AIDE & ICLR'25 & 57.5 & 68.4 & 34.9 & 33.7 & 24.8 & 56.9 & 72.1 & 57.3 & 57.6 & 51.5 \\
C2P-CLIP & AAAI'25 & 52.8 & 77.7 & 55.6 & 63.2 & 59.5 & 54.4 & 68.4 & \textbf{57.4} & 62.1 & 61.2 \\
SAFE & KDD'25 & 56.7 & 59.5 & 58.0 & 9.9 & 10.3 & 50.9 & 74.1 & 37.5 & 69.3 & 47.4 \\
\rowcolor{light-gray}
Sine  & (Ours) & \seedacc{\textbf{95.9}}{1.04} & \seedacc{\textbf{96.9}}{0.38} & \seedacc{\textbf{96.7}}{0.43} & \seedacc{\textbf{96.5}}{0.25} & \seedacc{\textbf{96.7}}{0.43} & \seedacc{\textbf{62.3}}{0.95} & \seedacc{78.4}{1.16} & \seedacc{52.2}{0.14} & \seedacc{\textbf{97.0}}{0.50} & \seedacc{\textbf{85.8}}{0.24} \\
\bottomrule[1pt]
\end{tabularx}
\caption{Detection accuracy (\%) by generator on \textsc{Synthbuster}, by platform on \textsc{WildRF}, and on GPT-Image 2. For Sine, the upper and lower entries give the mean and sample standard deviation, respectively, over three inference runs. The final column weights all nine subsets equally. Bold marks the highest displayed mean or point estimate in each column.
}
\label{sota_WildRF}
\end{table*}


As shown in \cref{sota_WildRF}, Sine has the highest displayed mean accuracy on the five \textsc{Synthbuster} subsets and GPT-Image 2. On \textsc{WildRF}, Sine leads on Facebook, while DIRE and C2P-CLIP lead on Reddit and Twitter, respectively. 
These differences highlight the challenge of detection under uncontrolled platform-specific processing.

\paragraph{Feature Visualization}

\begin{figure*}[!t]
    \centering
    \includegraphics[width=\textwidth]{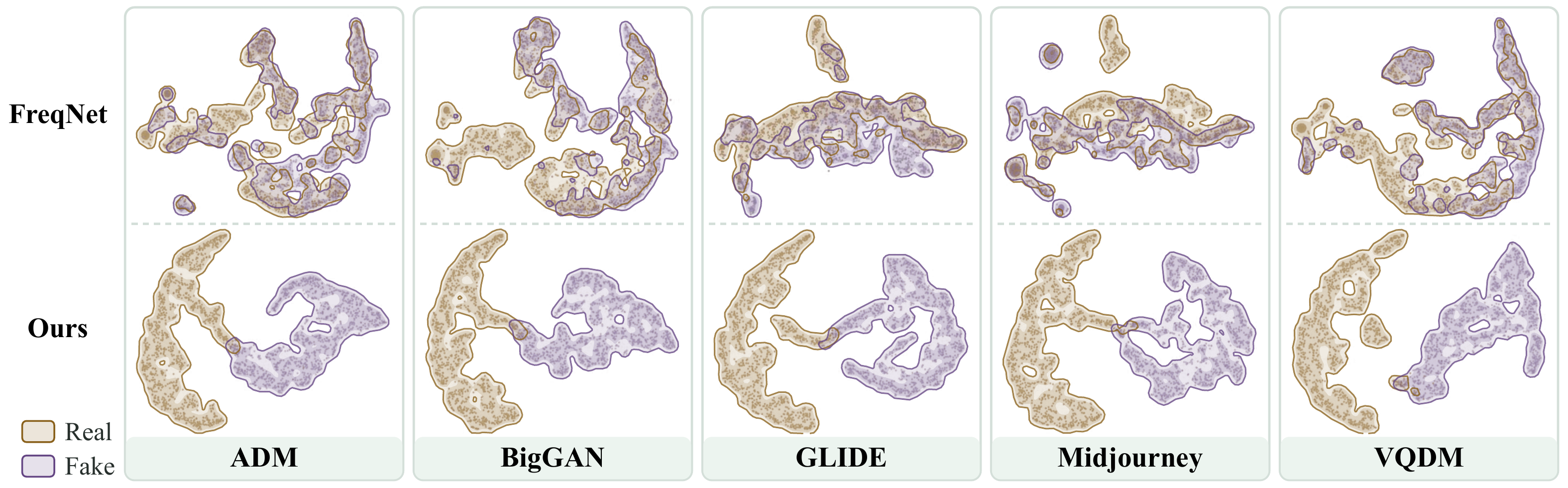}
    \caption{t-SNE projections of FreqNet features (top) and features from the proposed method (bottom). Columns show ADM, BigGAN, GLIDE, Midjourney, and VQDM. Real and generated samples occupy more distinct regions in the bottom row.}
    \label{tsne}
\end{figure*}

\Cref{tsne} shows t-SNE~\cite{tsne} projections for five \textsc{GenImage} subsets. For Sine, we extract one feature vector per image from its selected patch before the classification layer. Real and fake samples overlap in the FreqNet projections, notably on ADM and VQDM, and occupy more distinct regions in the corresponding Sine projections. 

\subsection{Robustness to Image Degradations}
\begin{figure*}[!t]
    \centering
    \includegraphics[width=\textwidth]{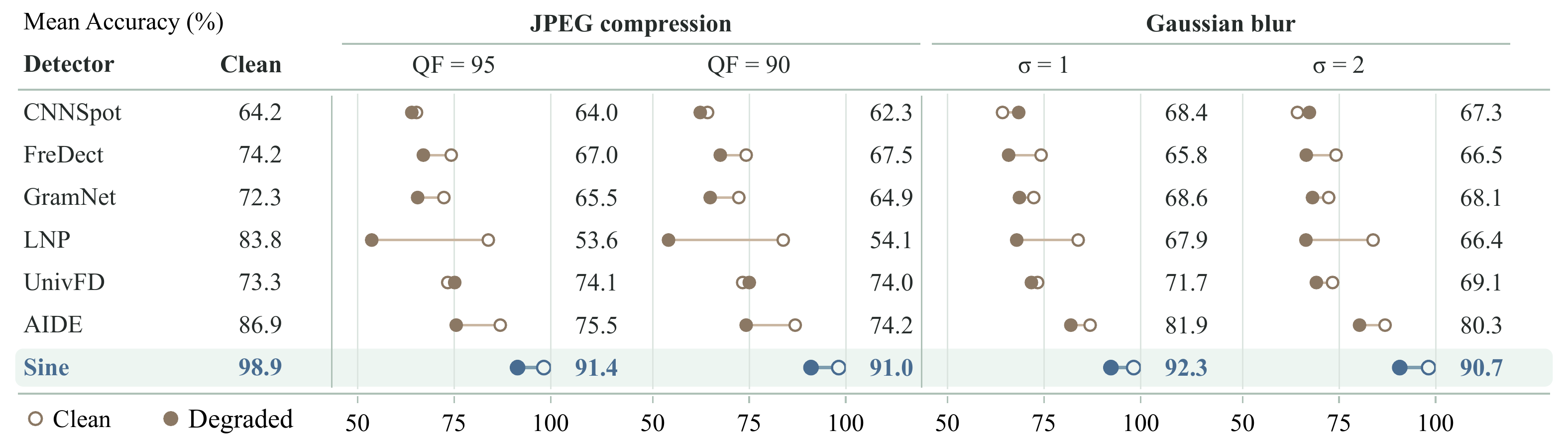}
    \caption{Mean detection accuracy (\%) on \textsc{GenImage} for clean images, two JPEG quality factors, and two Gaussian blur levels. Each panel compares the same seven detectors under one condition.}
    \label{fig:robustness}
\end{figure*}

\Cref{fig:robustness} compares mean accuracy on clean \textsc{GenImage} images and under JPEG compression and Gaussian blur. The clean reference for Sine is 98.9\%. Under JPEG compression, Sine achieves 91.4\% at quality factor 95. Under Gaussian blur, Sine obtains 92.3\% with a $3\times3$ kernel at $\sigma=1$. Under both degradation scenarios, Sine maintains its superior accuracy. 


\subsection{Sensitivity to Intensity Period and Patch Size}

\paragraph{Impact of the Intensity Period}

We investigate the intensity-domain period $T$ in \cref{tab:period}. This parameter controls the granularity with which the input intensity range is folded into the bounded response space. A smaller period makes the response vary more rapidly with intensity, while a larger period changes it more gradually. Among the evaluated settings, $T=8$ gives the highest mAcc and mAP.

\begin{table*}[!t]
\centering
\small
\setlength{\tabcolsep}{1mm}
\begin{tabularx}{\linewidth}{@{}c|CCCCCCCC|C@{}}
\toprule[1pt]
$T$ & \makecell{Mid-\\journey} & SD v1.4 & SD v1.5 & ADM & GLIDE & Wukong & VQDM & BigGAN & Mean \\
\midrule
4 & 91.58 / 98.05 & 92.03 / 97.02 & 91.87 / 97.10 & 90.80 / 97.11 & 93.07 / 98.84 & 91.57 / 97.30 & 90.47 / 95.96 & 90.83 / 95.82 & 91.52 / 97.15 \\
\rowcolor{light-gray}
8 & \textbf{98.47 / 99.88} & \textbf{99.21 / 99.96} & \textbf{99.26 / 99.94} & \textbf{98.49 / 99.87} & \textbf{98.69 / 99.90} & \textbf{99.12 / 99.94} & \textbf{99.13 / 99.94} & \textbf{99.00 / 99.92} & \textbf{98.92 / 99.92} \\
16 & 93.83 / 99.26 & 97.61 / 99.85 & 97.40 / 99.83 & 95.70 / 99.09 & 97.79 / 99.83 & 97.03 / 99.68 & 95.79 / 99.44 & 96.67 / 99.63 & 96.47 / 99.57 \\
32 & 74.48 / 94.33 & 97.22 / 99.75 & 97.17 / 99.71 & 95.95 / 99.58 & 90.97 / 99.01 & 96.37 / 99.60 & 95.43 / 99.33 & 95.82 / 99.57 & 92.92 / 98.86 \\
\bottomrule[1pt]
\end{tabularx}
\caption{Sensitivity to the intensity-domain period \(T\) on \textsc{GenImage}. Each generator column reports Acc / AP (\%), and the final column reports mAcc / mAP (\%). The highest means occur at \(T=8\).}
\label{tab:period}
\end{table*}

\paragraph{Impact of Patch Size}

We further investigate the initial crop size $k$ in \cref{tab:size}. A small patch contains fewer neighboring responses, making its structural-energy score more susceptible to isolated intensity variations and providing insufficient context for distinguishing broader spatial organization. Increasing $k$ incorporates more surrounding evidence and enables the classifier to analyze local structures over a wider region. However, an excessively large patch may contain heterogeneous textures and multiple image regions, while localized responses occupy a smaller proportion of the resized input. Among the evaluated settings, $k=64$ achieves the highest mAcc and mAP.

\begin{table*}[!t]
\centering
{\small
\setlength{\tabcolsep}{1mm}
\begin{tabularx}{\linewidth}{@{}c|CCCCCCCC|C@{}}
\toprule[1pt]
$k$ & \makecell{Mid-\\journey} & SD v1.4 & SD v1.5 & ADM & GLIDE & Wukong & VQDM & BigGAN & Mean \\
\midrule
16 & 94.27 / 99.58 & 92.88 / 98.35 & 92.51 / 98.30 & 91.38 / 97.00 & 93.29 / 98.95 & 92.24 / 97.48 & 91.12 / 96.73 & 91.65 / 97.47 & 92.41 / 97.98 \\
32 & 96.13 / 99.51 & 98.28 / 99.87 & 98.28 / 99.87 & 97.62 / 99.73 & 98.63 / \textbf{99.96} & 98.15 / 99.86 & 97.68 / 99.70 & 97.86 / 99.79 & 97.82 / 99.78 \\
\rowcolor{light-gray}
64 & \textbf{98.47} / 99.88 & \textbf{99.21 / 99.96} & \textbf{99.26 / 99.94} & \textbf{98.49 / 99.87} & \textbf{98.69} / 99.90 & \textbf{99.12 / 99.94} & \textbf{99.13 / 99.94} & \textbf{99.00 / 99.92} & \textbf{98.92 / 99.92} \\
128 & 97.89 / \textbf{99.89} & 98.74 / 99.95 & 98.54 / 99.90 & 94.18 / 99.70 & 95.92 / 99.75 & 98.10 / 99.91 & 96.74 / 99.86 & 96.68 / 99.81 & 97.09 / 99.84 \\
\bottomrule[1pt]
\end{tabularx}}
\caption{Sensitivity to the original crop size \(k\) on \textsc{GenImage}. Each generator column reports Acc / AP (\%), and the final column reports mAcc / mAP (\%). The highest means occur at \(k=64\). Bold includes ties.}
\label{tab:size}
\end{table*}


\subsection{Component and Patch-Selection Ablations}
\paragraph{Component-Wise Ablation.}
To validate the effectiveness of each component, we conduct ablation studies on three benchmark datasets (see \cref{tab:ablation}). The raw-pixel ResNet-50 baseline has the lowest mAcc on all three benchmarks. Patch selection alone improves mAcc on each benchmark. 

Sine embedding alone improves mAcc by 18.1 and 34.9 percentage points on \textsc{GenImage} and \textsc{Synthbuster}, respectively.
The full model achieves the highest mAcc and mAP on all three benchmarks, indicating that patch selection also contributes after embedding.

\begin{table}[!t]
\centering
\small
\begin{tabularx}{\linewidth}{@{}cc|CCC@{}}
\toprule[1pt]
Sine & Patch & \textsc{GenImage} & \textsc{Synthbuster} & \textsc{WildRF} \\
\midrule
$\times$ & $\times$ & 72.2 / 78.5 & 52.1 / 55.7 & 54.8 / 57.6 \\
$\times$ & $\checkmark$ & 79.8 / 82.2 & 54.7 / 76.4 & 55.6 / 62.3 \\
$\checkmark$ & $\times$ & 90.3 / 95.8 & 87.0 / 92.8 & 58.4 / 68.6 \\
\rowcolor{light-gray}
$\checkmark$ & $\checkmark$ & \textbf{98.9 / 99.9} & \textbf{96.6 / 99.3} & \textbf{64.3 / 80.1} \\
\bottomrule[1pt]
\end{tabularx}
\caption{Ablation of sine embedding and structural-energy patch selection. The four rows compare the baseline, each component alone, and the full pipeline (mAcc / mAP in \%).}
\label{tab:ablation}
\end{table}

\paragraph{Impact of Structural-Energy Patch Selection}

\begin{figure}[!t]
    \centering
    \includegraphics[width=\linewidth]{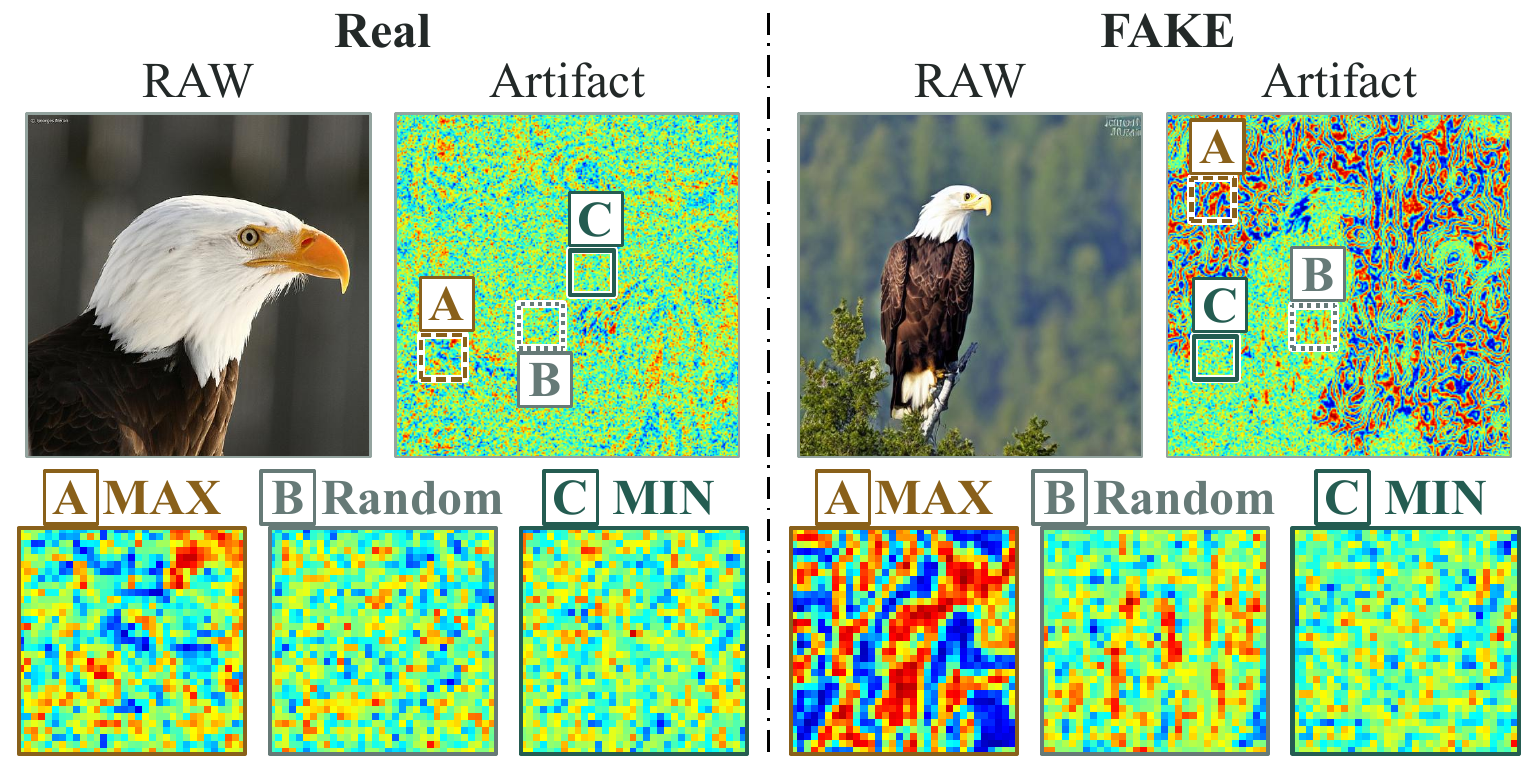}
    \caption{Patch selection on a real photograph (left) and a generated image (right). Each example shows the RGB input and its sine-embedded map.}
    \label{fig:patch}
\end{figure}

As reported in \cref{tab:patch-selection2}, we evaluate maximum-energy (MAX), minimum-energy (MIN), and random patch selection across three benchmarks. MAX achieves the best performance, showing that structural energy is a useful empirical proxy for patch informativeness. Random selection ranks second on all three benchmarks. \Cref{fig:patch} shows the RGB inputs and their sine-embedded maps for a real photograph and a generated image. The energy criterion can respond to local variation in both images, including natural edges and textures.

\begin{table}[!t]
\centering
\small
\begin{tabularx}{\linewidth}{@{}l|CCC@{}}
\toprule[1pt]
Selection & \textsc{GenImage} & \textsc{Synthbuster} & \textsc{WildRF} \\
\midrule
Random & 96.5 / 99.3 & 84.1 / 93.2 & 57.9 / 74.8 \\
MIN & 94.3 / 98.8 & 58.3 / 79.8 & 52.6 / 70.9 \\
\rowcolor{light-gray}
MAX & \textbf{98.9 / 99.9} & \textbf{96.6 / 99.3} & \textbf{64.3 / 80.1}  \\
\bottomrule[1pt]
\end{tabularx}
\caption{Comparison of random, minimum-energy (MIN), and maximum-energy (MAX) patch selection after sine embedding (mAcc / mAP in \%).}
\label{tab:patch-selection2}
\end{table}

\subsection{Computational Efficiency}


\Cref{tab:consumption} summarizes the reported operation counts, model sizes, and inference times. Sine has 23.51 M parameters, the lowest parameter count among the listed detectors. Its embedding introduces no learned parameters, and the classifier processes one selected patch per image without running other models. Sine's reported forward-pass time is 48.12~ms per batch of 64 inputs, excluding image I/O, data transfer, and preprocessing outside the model. 

\begin{table}[!t]
    \centering
    \small
    \setlength{\tabcolsep}{1mm}
    \begin{tabularx}{\linewidth}{@{}lc|CCC@{}}
        \toprule[1pt]
        Method & Venue & \makecell{Operation\\count (G)}
        & Params (M) & Time (ms) \\
        \midrule
        UnivFD & CVPR'23 & 51.90   & 202.05 & 51.39  \\
        DIRE   & ICCV'23 & 5572.90 & 576.17 & 255.76 \\
        AIDE   & ICLR'25 & 637.00  & 253.70 & 105.30 \\
        \rowcolor{light-gray}
        Sine   & (Ours)  & 345.38  & \textbf{23.51} & \textbf{48.12} \\
        \bottomrule[1pt]
    \end{tabularx}
    \caption{Computational costs at a common input resolution and a batch size of 64. For Sine, the operation count is reported in GMACs per batch, as estimated by THOP, and time is the model forward-pass latency per batch.}
    \label{tab:consumption}
\end{table}


\section{Conclusion}

We presented a compact detector that combines sine-based nonlinear intensity embedding, structural-energy patch selection, and a convolutional classifier. The pointwise embedding redistributes local intensity variations within a bounded response space while retaining their spatial indexing. Patch selection directs the classifier toward the region with the strongest local structural response. Experiments across multiple benchmarks demonstrate strong cross-generator performance with a compact model.

\section*{Acknowledgments}
This work was supported in part by the National Natural Science Foundation of China under Grants 62571379 and 62271361, the Hubei Provincial Natural Science Foundation under Grant 2024BAB039 and 2026AFB663, the State Key Laboratory of Multimedia Information Processing Open Fund under Grant SKLMIP-KF-202602, JSPS KAKENHI Grant Number JP24KK0209, ROIS NII Open Collaborative Research 2026 under Grant 262S09-24656, the Forest Digital Twin Project under the Partnership Agreement for Social Value Creation between UTokyo and SMBC Group, and the Fundamental Research Funds for the Central Universities under Grant 104972026KFYzxk0029.

\bibliography{aaai2027}


\end{document}